\documentclass[10pt,twocolumn,letterpaper]{article}

\PassOptionsToPackage{table}{xcolor}
\usepackage[pagenumbers]{cvpr}

\usepackage{pifont}
\newcommand{\envelope}{\ding{41}}

\usepackage[margin=0.7in]{geometry}
\usepackage{booktabs,tabularx,array}
\newcolumntype{P}[1]{>{\raggedright\arraybackslash}p{#1}}
\newcolumntype{Y}{>{\raggedright\arraybackslash}X}

\definecolor{avgcol}{HTML}{F1F5FA}
\definecolor{bestrow}{HTML}{FAF4EE}
\definecolor{hdrgray}{HTML}{59616A}
\definecolor{hdrblue}{HTML}{315F85}
\definecolor{hdrbrown}{HTML}{9A683D}
\definecolor{hdrgreen}{HTML}{1fc600}
\definecolor{hdrred}{HTML}{FF2C2C}

\definecolor{cvprblue}{rgb}{0.21,0.49,0.74}
\usepackage[pagebackref,breaklinks,colorlinks,allcolors=cvprblue]{hyperref}

\hypersetup{
  pdftitle={Lessons, Not Gradients: Experience-Driven Learning for Robotic Agents},
  pdfauthor={Yuen Fui Lau, Nga Teng Chan, Yichen Luo, Mohamed Sobhy Morsi, Zile Kang, Qifeng Chen}
}

\title{Lessons, Not Gradients: Experience-Driven Learning for Robotic Agents}

\author{Yuen Fui Lau\textsuperscript{1\textdagger},\
Nga Teng Chan\textsuperscript{1\textdagger},\
Yichen Luo\textsuperscript{1\textdagger},\
Mohamed Sobhy Morsi\textsuperscript{1},\\[0.15em]
Zile Kang\textsuperscript{1},
Qifeng Chen\textsuperscript{1\envelope}\\[0.6em]
{\small\textsuperscript{1}The Hong Kong University of Science and Technology}\\[0.3em]
{\small\textsuperscript{\textdagger}Equal contribution\qquad
\textsuperscript{\envelope}Corresponding author}
}

\begin{document}
\maketitle
\begin{abstract}

Adapting robotic policies to unfamiliar tasks through fine-tuning requires additional training and task-specific robot data collection. Agentic robot policies can avoid task-specific training by using frozen foundation models to generate actions or executable control programs at inference time. However, adaptation through self-exploration can still require repeated robot-environment interactions. These challenges motivate learning mechanisms that reuse past experience to assist decisions on new tasks. In this work, we introduce an experience-driven learning framework that develops generalizable strategies and accumulates reusable knowledge through task-directed self-exploration and self-reflection. Using a frozen vision-language model, our framework enables the agent to reflect on past observations, actions, and outcomes, extract high-level insights from successes and failures and consolidate them to guide future decision-making, action selection and recovery. We further investigate in-context learning from video demonstrations to reduce the robot-environment interactions required for adaptation to new tasks. On RoboDojo, our framework improves weighted average task score by 5.8 points over PyRUA-Lean. Task performance improves as experience accumulates through iterative interaction, with video demonstrations providing an additional gain of 10.15 points after five in-context learning iterations compared with learning from interaction alone, while model parameters remain fixed.

\end{abstract}

\section{Introduction}
\label{sec:intro}

\begin{figure}[t!]
  \centering
  \includegraphics[width=\columnwidth]{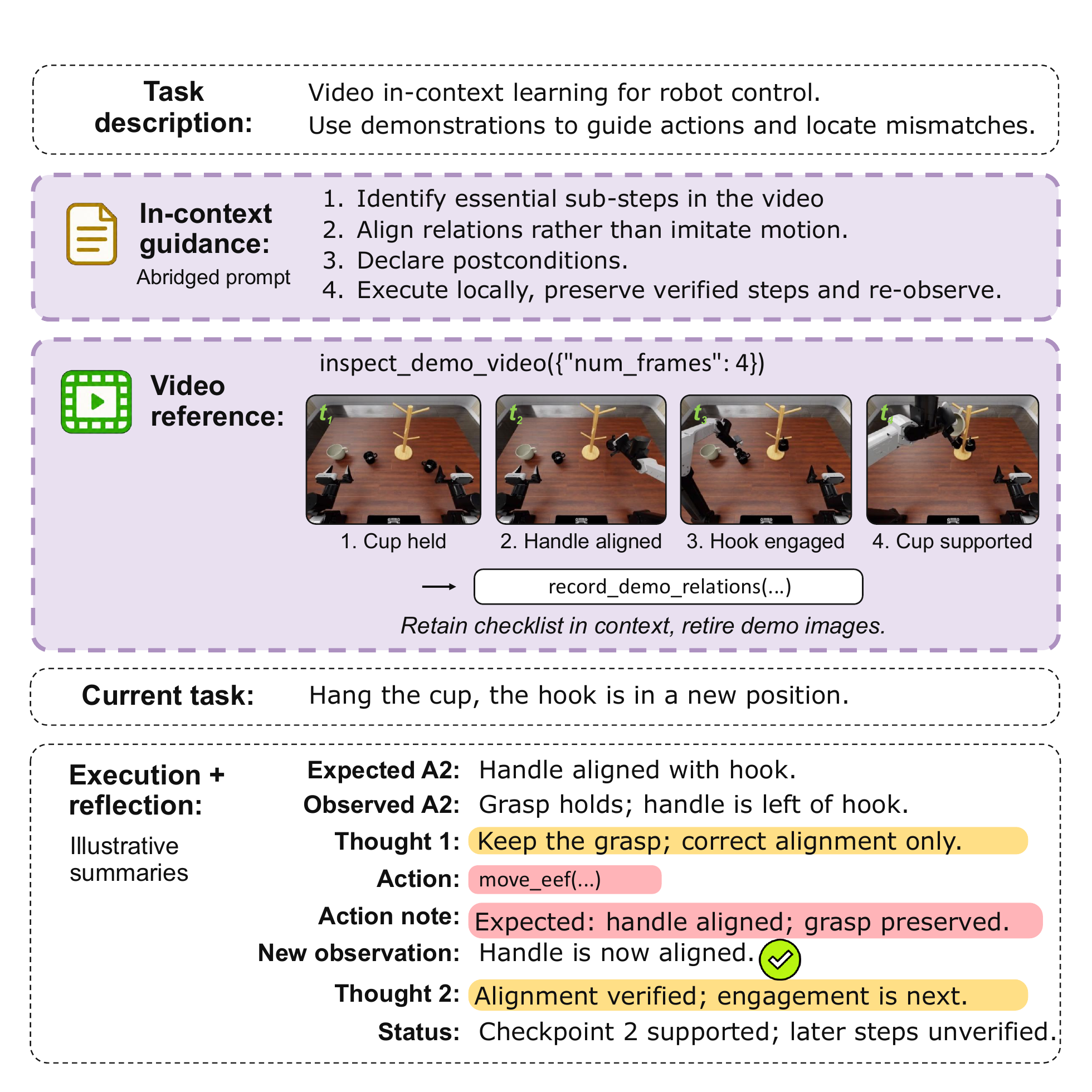}
  \caption{\textbf{Video-guided in-context adaptation.} An illustrative cup-hanging example shows how demonstration frames are distilled into an ordered checklist of subgoals: grasping, handle alignment, hook engagement, and support. With the hook in a new position, the agent compares the expected relation with current observations, corrects alignment while preserving the grasp, and verifies the result before proceeding. Purple regions show the demonstration-derived context; the execution summaries illustrate how this guidance informs local correction without updating model parameters.}
  \label{fig:in_context_learning}
\end{figure}

Large language models (LLMs) and vision--language models (VLMs) provide foundations for agents that interpret observations, reason about tasks and revise their actions using external feedback~\cite{yao2022react}.
However, extending this reasoning-and-acting loop to robotics requires grounding decisions in continuous motions whose outcomes depend on object geometry, contact conditions and uncertain observations~\cite{huang2026rax,lu2026aspire}.
A valid command or semantically plausible plan can still fail to establish a stable grasp, maintain support or avoid a collision.Finding a successful solution can therefore require repeated execution and recovery, consuming interaction time and reset effort.This makes interaction-efficient adaptation a central challenge for robotic agents. Remarkable progress has been made in robotic manipulation with vision-language-action (VLA) models~\cite{intelligence2026pi, zhu2026harp, chen2026one, xia2026action} and world action models (WAMs)~\cite{ye2026dreamzero, liu2026agentic, zhou2026swam}, yet parameter-based adaptation to new tasks still requires collection of task-relevant robot data and additional training~\cite{xing2026fine,govind2026world,zhou2026evo}.
Agentic robot policies offer a complementary approach by using frozen foundation models to generate actions or executable control programs at inference time~\cite{huang2026rax}.
Execution feedback enables these agents to refine their solutions and acquire new capabilities and behaviors.
Recent systems retain their discoveries as executable skills or conditional guidance for subsequent tasks~\cite{huang2026rax,li2026embodiedevo,lu2026aspire}.
However, discovering and validating reusable solutions can still require many execution rollouts~\cite{lu2026aspire}.
Effective reuse depends on extracting knowledge that remains applicable beyond the original task.
A trajectory records a particular execution, whereas a transferable strategy connects action choices and their effects to relevant physical conditions.
Applying a stored strategy therefore requires checking whether its supporting conditions hold in the current scene~\cite{lu2026aspire}.
For example, checking whether an object is supported before release can guide placement across different objects and target poses.
ExpeL illustrates how cross-task insights can be extracted from experience in language-agent environments~\cite{zhao2024expel}.
For robotic manipulation, the challenge is to ground such insights in current observations so that past experience guides action selection before extensive new exploration is needed.

We introduce an experience-driven learning framework that combines reflective self-exploration with knowledge accumulation in a shared library of conditional strategies.
Within each episode, the agent uses a frozen VLM to compare intended and observed action effects and select its next action based on current observations and retrieved knowledge.
After each acquisition episode, a reviewer examines the recorded observations, actions, and outcomes to distil general strategies and reusable knowledge from successes and failures.
These insights are consolidated into persistent memory and a strategy library, providing guidance for subsequent tasks while model parameters remain fixed.
Each strategy specifies applicability, action guidance, checks, recovery and limits to connect stored experience to current observations.
Video demonstrations offer a complementary source of experience without requiring the agent to execute the demonstrated interactions itself.
VLMimic, for example, grounds object-centric interactions from videos and represents skills through semantic and geometric constraints~\cite{chen2024vlmimic}.
In our framework, an offline video reviewer analyses temporally ordered frames to extract subgoals, visible prerequisites and ordering constraints from observed actions and outcomes.
The reviewer consolidates these insights into transferable knowledge and generalizable strategies in the same strategy library, allowing experience from both sources to guide strategy selection and failure recovery in future tasks.

The evaluation design on the RoboDojo simulation benchmark~\cite{chen2026robodojo} compares an agent with memory and self-improvement and an agent additionally supplied with video-derived knowledge via in-context learning. The design holds the VLM, action interface and initial guidance fixed across conditions and freezes each acquired knowledge snapshot during target-task evaluation.
These comparisons are designed to examine whether accumulated source-task experience improves first-attempt execution on different target tasks, how task score changes as experience accumulates and whether demonstration-derived guidance increases task-completion rate within a fixed environment-step budget.

\begin{figure*}[t!]
\begin{center}
  \includegraphics[width=1.0\textwidth]{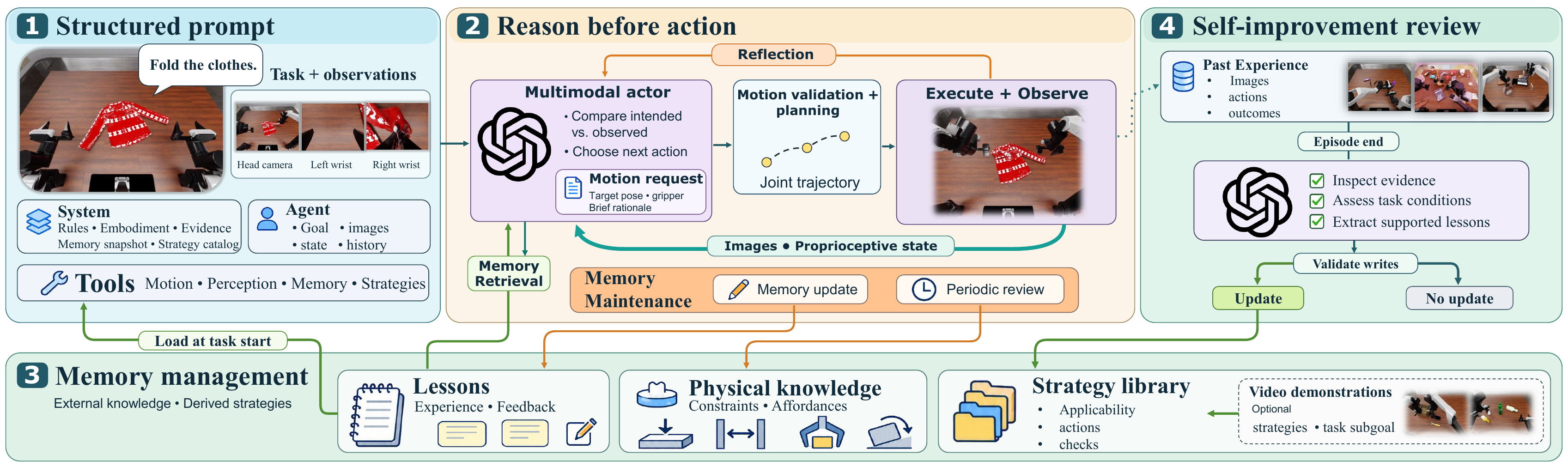}
\end{center}
  \caption{\textbf{Overview of experience-driven robotic learning.} (1) A structured prompt combines the task, observations, robot state, and available knowledge. (2) The multimodal actor compares intended and observed effects, selects a motion request, and receives new observations after motion validation, planning, and execution. (3) Persistent memory stores task lessons, physical knowledge, and conditional strategies for retrieval in subsequent tasks; video demonstrations provide additional strategies and subgoals. (4) At episode end, a reviewer inspects recorded experience and proposes evidence-grounded knowledge updates. Together, these components connect action, reflection, and knowledge reuse while keeping model parameters fixed.}
  \label{fig:manipulation_pipeline}
\end{figure*}

\section{Related Work}
\label{sec:related_work}

\subsection{Vision--Language Models for Robot Control}

Recent advances in large language models (LLMs) and
vision--language models (VLMs) have enabled robots to
interpret natural-language instructions, reason about
visual observations, and generate actions through
structured control interfaces.
SayCan grounds language-model plans in learned robotic
affordances, while Inner Monologue incorporates
environmental feedback into iterative planning
\cite{ahn2022can,huang2022inner}.
Other approaches, including Code as Policies, ProgPrompt,
and VoxPoser, generate executable robot programs,
situated task plans, or spatial representations to
facilitate language-conditioned manipulation
\cite{liang2023code,singh2022progprompt,huang2023voxposer}.
In parallel, vision--language--action (VLA) models,
such as RT-2, OpenVLA, $\pi_0$, and $\pi_{0.5}$,
learn visuomotor policies that map visual observations
and language instructions to robot actions
\cite{brohan2023rt,kim2024openvla,black2024pi_0,
intelligence2025pi_}.
These approaches provide important foundations for
language-guided robotic control.
However, policy learning and instruction-conditioned
control address a different emphasis from our central
question: how an agent can consolidate its own task
experience into persistent knowledge that remains
useful across subsequent tasks.

\subsection{Experience-Driven Robot Agents and
Continual Skill Learning}

Recent research has explored how language agents can
improve their behavior by accumulating experience,
reflecting on previous attempts, and reusing acquired
knowledge.
Voyager develops an open-ended skill library through
executable programs, while Reflexion and ExpeL
investigate the use of textual feedback and
experience-based memory to improve subsequent attempts
\cite{wang2023voyager,shinn2023reflexion,zhao2024expel}.
In robotics, Lifelong Robot Learning
investigates the acquisition of composable and
generalizable skills for embodied control
\cite{tziafas2024lifelong, wan2024lotus, yao2025think, meng2025preserving}.

More recent agentic robotic systems extend these
ideas to physical interaction and autonomous program
improvement.
CaP-X investigates coding agents for robot
manipulation \cite{fu2026cap}.
ASPIRE uses fine-grained multimodal execution traces
to diagnose failures, refine robot programs, and
consolidate validated repairs into a reusable skill
library \cite{lu2026aspire}.
RAX scales online exploration across diverse robotic
embodiments, converting successful interaction
strategies into autonomous programs and retaining
verified skills in persistent memory
\cite{huang2026scaling}.
Related efforts, including ENPIRE and SimEX,
further explore agentic self-improvement through
interaction, simulation, and execution feedback
\cite{xiao2026enpire,hu2026simex}.
Other approaches investigate few-shot discovery of
manipulation strategies and long-horizon task
execution through subtask exploration and
transition-aware memory
\cite{kang2026encore,xu2026don}. These studies demonstrate that robotic agents can
improve through accumulated experience without
necessarily updating the underlying language-model
parameters.
Our work investigates a complementary approach to
experience consolidation.
Rather than focusing primarily on program refinement
or the accumulation of executable skills, we
consolidate heterogeneous experiences into
evidence-grounded textual knowledge.
Specifically, the agent reflects on intended and
observed action effects during task execution,
reviews interaction histories after task completion,
and extracts reusable lessons, physical constraints,
and task strategies for persistent memory.
This knowledge is subsequently retrieved to guide
future action-level decisions.

\subsection{Learning from Interaction and
Video Demonstrations}

Robot learning has traditionally leveraged expert
demonstrations and teleoperated datasets to acquire
visuomotor behaviors.
Large-scale robot datasets and generalist policies,
including Open X-Embodiment and Octo, provide
representative approaches to learning robotic
behaviors from demonstrations
\cite{o2024open,octo2024}.
Diffusion-based visuomotor policies further
demonstrate the effectiveness of learning robot
actions from demonstration data
\cite{chi2025diffusion}.
More recent video-based and world-action models,
such as Cosmos Policy and Video Prediction Policy 2,
explore the use of video representations for
visuomotor control and action planning
\cite{kim2026cosmos,guo2026video}. In addition to learning directly from action
demonstrations, visual demonstrations can provide
task-level information without requiring explicit
action trajectories.
For example, RAX uses image sequences of successful
task completions, without corresponding actions or
states, as contextual guidance for online exploration
\cite{huang2026scaling}.
Such approaches highlight the potential of visual
demonstrations as an additional source of experience
for robotic agents.

Our framework treats task interactions and video
demonstrations as complementary sources of knowledge.
Online interaction provides direct evidence of action
outcomes, execution failures and physical constraints,
whereas offline video review provides an additional
source for identifying task strategies and reusable
behavioral knowledge.
Rather than using video demonstrations solely as
policy-training data or action trajectories to imitate,
our agent reviews them to extract evidence-grounded
textual skills.
Together with knowledge consolidated from direct
interaction, these skills are stored in persistent
memory and retrieved to support subsequent robotic
decisions, without updating the underlying model
parameters.

\section{Method}
\label{sec:method}

Learning across robotic tasks requires an agent to connect its experiences to later decisions. We implement this process as an experience-driven learning loop. The agent acquires experience through task-directed self-exploration and video demonstrations, reflects on observed behaviour, consolidates conditional lessons, and reuses those lessons during subsequent tasks. A pretrained vision--language model (VLM) performs action selection and experience interpretation. This learning loop enables the agent to develop new task-solving capabilities while keeping parameters fixed.

\subsection{Problem Definition}
\label{sec:problem_definition}

We consider tasks specified by natural-language instructions $g$. Let $x_\ell$ denote the full environment state, including physical configuration and task progress at executed environment step $\ell$. Its dynamics are $x_{\ell+1}\sim P(\cdot\mid x_\ell,\mathbf{v}_\ell)$ under a low-level robot command $\mathbf{v}_\ell$. The actor does not observe $x_\ell$ directly. Its observation consists of RGB images, proprioceptive robot state, execution feedback and budget metadata, given by
\begin{equation}
\begin{aligned}
    \mathbf{r}_t
    &= [\mathbf{q}_t;\,\mathbf{y}_t^L;\,\mathbf{y}_t^R;\,
        \rho_t^L;\,\rho_t^R],\\
    o_t &= (\mathcal{I}_t,\mathbf{r}_t,\varepsilon_t,\beta_t),
\end{aligned}
\label{eq:robot_observation}
\end{equation}
where $t$ indexes model--tool rounds and $L,R$ denote the two arms. Here, $\mathcal{I}_t$ contains the supplied RGB images from the head and wrist cameras, and $\mathbf{q}_t\in\mathbb{R}^{12}$ contains arm joint positions in radians. Each $\mathbf{y}_t^a\in\mathbb{R}^{6}$ represents the grasp-point pose derived from the reported flange pose. Positions are in metres in a world-aligned workspace frame whose origin is the environment origin. The scalar $\rho_t^a\in[0,1]$ is the reported normalized gripper-control value. The feedback $\varepsilon_t$ contains available target-arrival errors and $\beta_t$ is the remaining environment-step budget. Images are sampled at observation updates and reused between updates. A model request $u_t$ selects a tool and its arguments. Motion requests specify Cartesian grasp-point targets and gripper commands. A planner converts them into joint-space command sequences. Information requests retrieve knowledge or compute additional evidence without moving the robot. The actor can also terminate an attempt. Several model--tool rounds can therefore share one physical observation, whereas a motion sequence can consume multiple environment steps. We keep these two interaction counts separate.

Let $\mathcal{K}=(M,\mathcal{S})$ denote persistent knowledge, comprising compact memory $M$ and a strategy library $\mathcal{S}$. Given knowledge $\mathcal{K}_{\mathrm{src}}$ accumulated from source tasks and available demonstrations, we seek to improve performance on different target tasks. For an interaction budget $H$, define
\begin{equation}
    F_H(\mathcal{K}_{\mathrm{src}})
    =\mathbb{E}_{g\sim p_{\mathrm{tgt}}}
    \left[
        \Pr\!\left(
            L_g\leq H
            \mid g,\mathcal{K}_{\mathrm{src}},\theta_0
        \right)
    \right],
\label{eq:adaptation_objective}
\end{equation}
where $p_{\mathrm{tgt}}$ is the target-task distribution. For the task's completion set $\mathcal{G}_g$, $L_g=\inf\{\ell\mid x_\ell\in\mathcal{G}_g\}$ counts executed environment steps until completion, with $L_g=\infty$ if the set is never reached. Our objective is to increase $F_H$, particularly under limited interaction budgets. Adaptation changes knowledge and inference context while the pretrained parameters $\theta_0$ remain fixed.

\subsection{Reflective Self-Exploration}
\label{reflective-self-exploration-reason-before-act}

\begin{figure}[t!]
  \centering
  \includegraphics[width=\columnwidth]{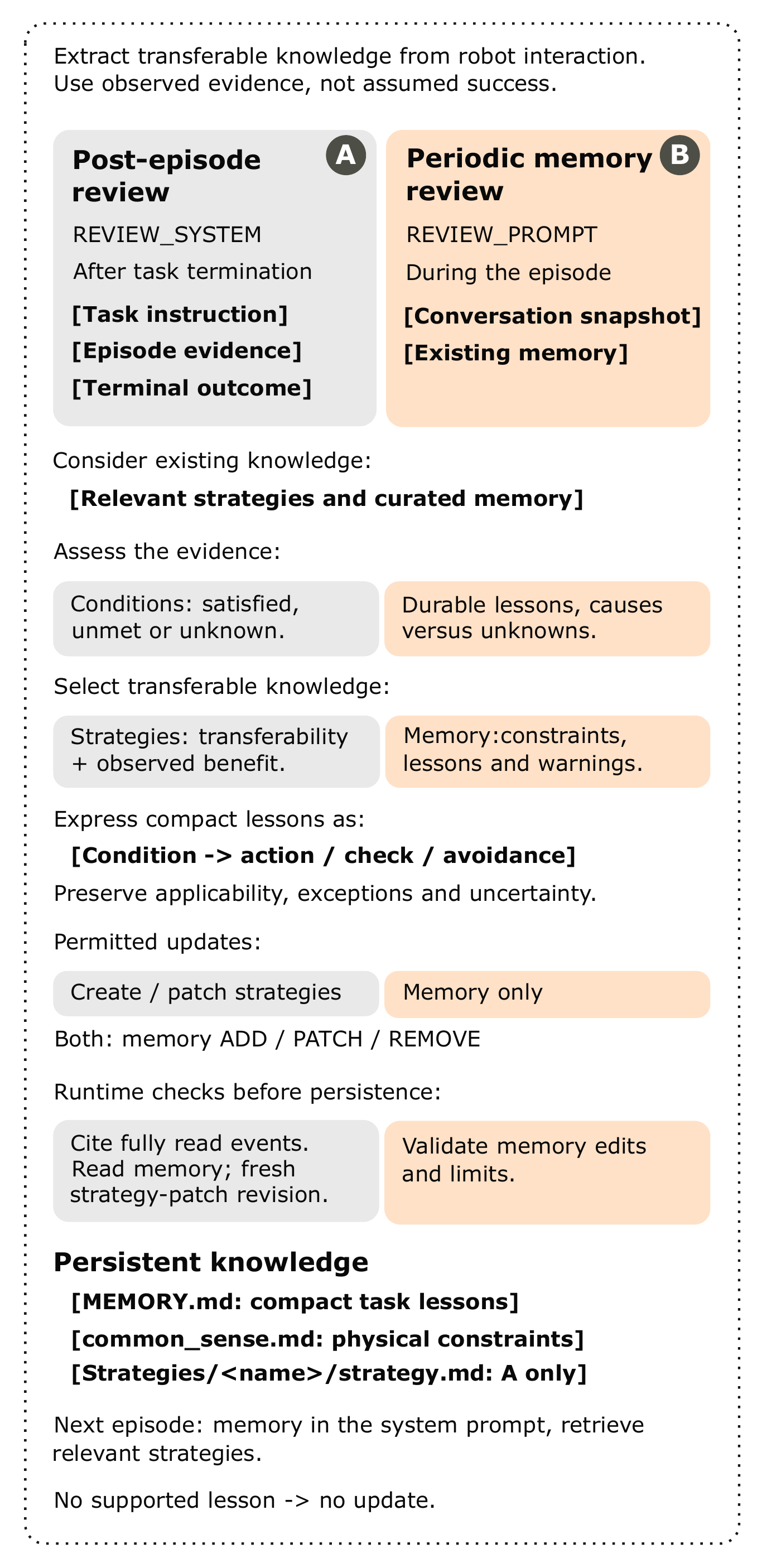}
  \caption{\textbf{Reviewer prompts for extracting knowledge from robot interaction.}
  \textbf{(A)} The post-episode reviewer runs after task termination on the task instruction, episode evidence and terminal outcome, and may create or patch strategies as well as edit memory.
  \textbf{(B)} The periodic reviewer runs during the episode on a conversation snapshot and the existing memory, and may edit memory only.
  Both reviewers weigh the evidence against relevant existing knowledge, separate supported findings from unknowns, and write each lesson as a condition paired with an action, check or avoidance, keeping its applicability and uncertainty.
  Runtime checks validate every edit before it persists, and knowledge is left unchanged when no lesson is supported.
  In the next episode, memory is loaded into the system prompt and relevant strategies are retrieved, with model parameters fixed.}
  \label{fig:insight_extraction}
\end{figure}

The agent assesses task progress by comparing the intended physical effects of its actions with observed outcomes. Following the interleaving of reasoning and action in ReAct~\cite{yao2022react}, the VLM is prompted before each action to review the available observations and execution feedback, distinguish successful, failed, and incomplete attempts, and identify when the evidence is insufficient to determine the outcome. It summarizes this assessment in a brief action note that guides whether to proceed, take corrective action, or gather additional information.

For either arm, let $\mathbf{y}^{\mathrm{obs}}_t \in \mathbb{R}^{6}$ denote its observed grasp-point pose and $D_t \subseteq \{1,\ldots,6\}$ the indices of the pose components specified in a motion request. The target pose is constructed as
\begin{equation}
    y^{\star}_{t,j} =
    \begin{cases}
        a_{t,j}, & j \in D_t,\\
        y^{\mathrm{obs}}_{t,j}, & j \notin D_t,
    \end{cases}
    \label{eq:sparse_pose_target}
\end{equation}
where $a_{t,j}$ is the absolute target value for component $j$, and unspecified components retain their observed values. Gripper commands are specified separately as normalized control targets in $[0,1]$, with $0$ denoting closed and $1$ denoting open. The execution layer validates the numerical command arguments, converts grasp-point targets to flange poses, and plans a joint-space trajectory from the measured joint configuration. Requested gripper changes are applied after the planned arm-motion phase, independently of measured contact or arrival at the target pose. Subsequent observations provide the measured pose and the position and orientation errors relative to the requested target, supplying execution feedback for the next decision. To support observation analysis, the actor can also create and reuse auxiliary computational routines that process copies of images and robot state. Their outputs are incorporated into the actor's working context to inform subsequent decisions, while robot motion is issued through the pose-and-gripper control interface. Executed actions and their observed outcomes are recorded in the episode journal for retrospective review and knowledge extraction.

\subsection{Retaining and Reusing Lessons}
\label{retaining-and-reusing-lessons-memory-management}

\begin{figure*}[t!]
  \centering
  \includegraphics[width=\textwidth]{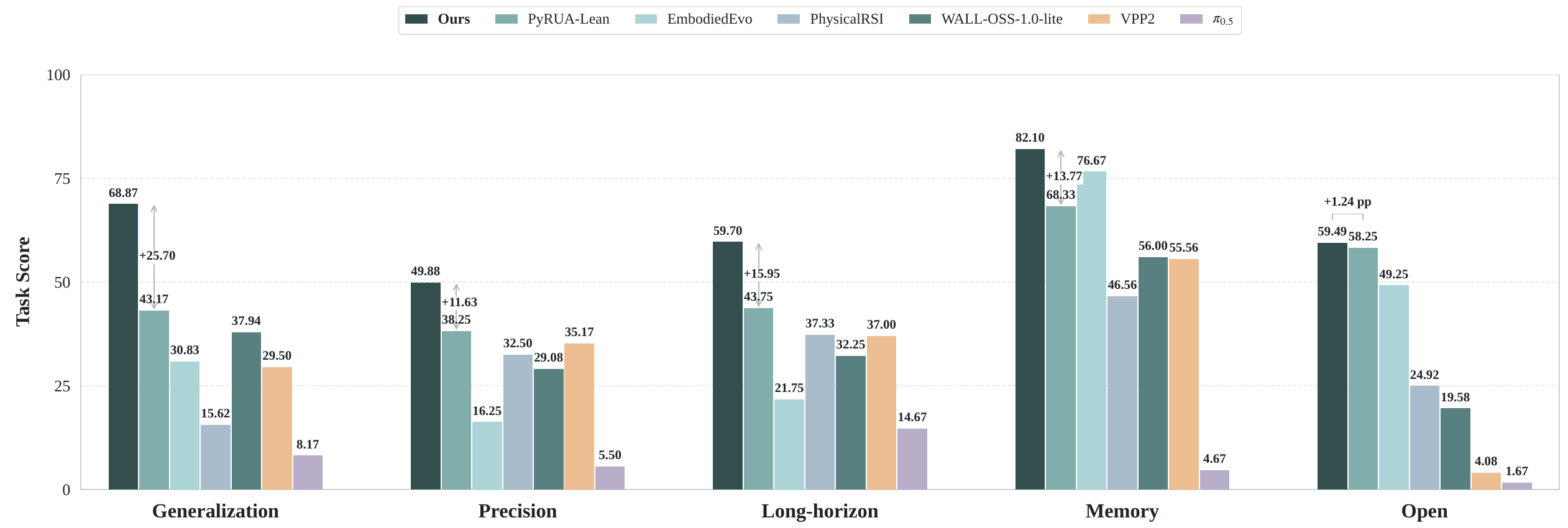}
  \caption{\textbf{RoboDojo performance across five capability dimensions.} Bars compare our framework with agentic and VLA/WAM reference methods on Generalization, Precision, Long-horizon, Memory, and Open tasks. The plotted metric is task score and annotations indicate the difference from PyRUA-Lean in percentage points. }
  \label{fig:robodojo_scores}
\end{figure*}

An episode trace preserves what happened in a particular scene, but reuse requires guidance about what to do and when. We separate working context $h_t$, an episode journal $J_e$, and persistent knowledge $\mathcal{K}$. The journal records observations, model exchanges, attempted actions, execution records, and terminal outcomes. Memory $M$ retains compact decision rules, environment conventions, and physical common sense. Each strategy $s_i\in\mathcal{S}$ organizes procedural guidance into Applicability, Procedure, Checks, Recovery, and Limits, linking suggested actions to observable conditions and failure responses. At reset, the actor loads memory into its prompt and takes a strategy-library snapshot $\overline{\mathcal{S}}_e$. From catalogue names and descriptions, the VLM selects documents to read, yielding
\begin{equation}
\begin{aligned}
    z_t &= \operatorname{Read}(s_i,\overline{\mathcal{S}}_e),\\
    h_{t+1} &= h_t\oplus[u_t;z_t],
\end{aligned}
\label{eq:strategy_retrieval}
\end{equation}
where $z_t$ is the complete selected document and $\oplus$ appends the request and result. Retrieval is model-selected, and the actor is prompted to assess applicability against current observations before using the guidance.

Successful writes change persistent storage, and newly published strategies enter the actor's retrieval snapshot at the next reset. Memory snapshots are also loaded at reset and may be refreshed by optional context compaction. Foreground memory-tool exchanges remain in the dialogue. This distinction separates retained knowledge from the knowledge available to a particular decision.

\subsection{Learning from Interaction and Video}
\label{learning-from-interaction-and-video-self-improvement-review}

We use source-specific reviewers to identify transferable knowledge and generalizable strategies to constrain what can enter persistent storage.

\paragraph{Interaction review.}
During an episode, an asynchronous reviewer periodically examines available actor context and may update compact memory. After completion, a terminal reviewer accesses $J_e$, including before-decision and post-action observations, action records, model responses, and available terminal success flags. These flags support retrospective review rather than actor observations. The reviewer can inspect historical images and existing knowledge before proposing edits. The reviewer is prompted to distinguish satisfied, unmet, and unknown success conditions, then extract conditional strategies or supported failure lessons. It may create a strategy, narrow an existing strategy after a counterexample, update memory, or leave persistent knowledge unchanged. For a proposed edit $\delta_n$ citing evidence $E_n$, let $b_n\in\{0,1\}$ indicate whether publication succeeds, with
\begin{equation}
    \mathcal{K}^{(n+1)}=
    \begin{cases}
        \operatorname{Apply}(\mathcal{K}^{(n)},\delta_n),
            & b_n=1,\\
        \mathcal{K}^{(n)}, & b_n=0.
    \end{cases}
\label{eq:knowledge_update}
\end{equation}
The edit index $n$ is independent of interaction round $t$. Terminal-review edits must cite fully read current-episode journal entries and satisfy the relevant target-read requirements. Strategy patches also require the current document revision. These checks establish evidence access and document validity. The reviewer assesses benefit and applicability. Writes commit independently per target.

\paragraph{Video-derived insights and subgoals.}
Video demonstrations provide additional examples without requiring those exploratory actions. A reviewer processes temporally ordered RGB samples,
\begin{equation}
    \mathcal{F}(V)=\{(\tau_i,I_i)\}_{i=1}^{N},
    \qquad \tau_1\leq\cdots\leq\tau_N,
\label{eq:video_evidence}
\end{equation}
where $\tau_i$ is the timestamp of frame $I_i$. Baseline samples arrive in chronological batches, and additional samples can be requested around uncertain transitions. Neither paired robot commands nor official outcome labels are required. The reviewer is prompted to identify subgoals and constraints involving alignment, grasp retention, support transfer, and release. These subgoals and constraints specify the desired outcomes and conditions to verify in a new scene. The reviewer examines the existing strategy catalogue and reads every strategy that covers or is related to the extracted knowledge before proposing an addition. Adding a strategy to the library requires the reviewer to receive all baseline video samples, read the identified strategy documents, and cite evidence from at least two distinct timestamps. For a proposed strategy $s$ with cited frame indices $E_s$,
\begin{equation}
    E_s\subseteq A_V,
    \qquad |\{\tau_i:i\in E_s\}|\geq 2,
\label{eq:video_temporal_support}
\end{equation}
where $A_V$ indexes frames delivered in completed reviewer requests. A new strategy must satisfy the document format and have a new name and a non-duplicate normalized body. These checks establish the provenance and format of each proposed strategy. This pathway creates new strategies in the shared library and provides recommendations for changes to existing strategies.

\section{Experiments}
\label{sec:experiments}

\begin{figure}[t]
  \centering
  \includegraphics[width=\columnwidth]{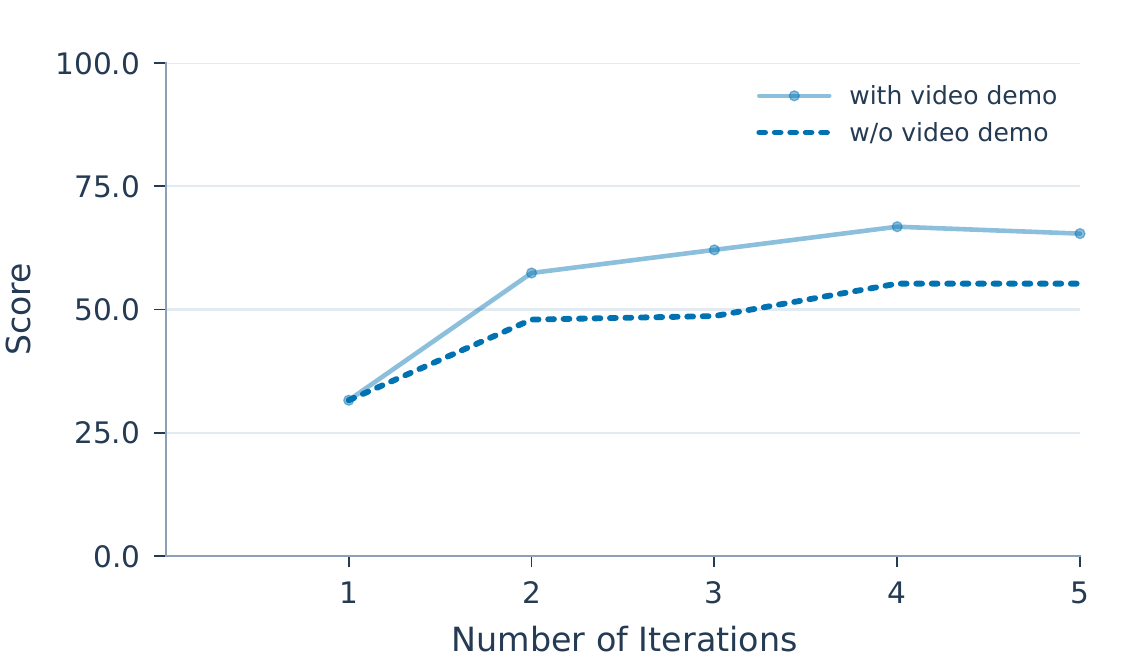}
  \caption{\textbf{Learning from accumulated experience with and without video demonstrations.}
  RoboDojo task score over five learning iterations, each a pass through the same 54 tasks with a new seed. Experience is accumulated after every pass and reused in the next.
  Both conditions start at about $31.6$.
  With video demonstrations (solid), the score reaches $57.41$ at iteration two, already above the $55.25$ that interaction alone (dashed) attains at iteration five, and ends at $65.4$, a further $10.15$ points.}
  \label{fig:in_context_robodojo}
\end{figure}

In this section, we evaluate our framework on three robotic manipulation benchmarks, RoboDojo, RoboTwin 2.0 and RoboCasa365. Our experiments aim to address the following key questions.
\begin{itemize}
    \item \textbf{Q1.} Can our framework improve robotic manipulation performance with a fixed vision--language model?
    \item \textbf{Q2.} Which manipulation capabilities show the strongest gains in task progress and completion?
    \item \textbf{Q3.} Do video demonstrations improve learning from interaction?
\end{itemize}

\subsection{Experimental setup}
\label{sec:exp_setup}

\begin{table*}[t]
\centering
\caption{\textbf{RoboDojo success rates across five capability dimensions.}
Success rates are reported in percent. Average is the unweighted mean of the five dimensions. Our framework achieves the highest reported category-balanced average of $57.82\%$. Bold values indicate the highest success rate in each column.}
\label{tab:experience-conditions}
{\small
\setlength{\tabcolsep}{4pt}\renewcommand{\arraystretch}{1.45}\begin{tabular*}{\textwidth}
{@{\extracolsep{\fill}}l *{5}{c}
>{\columncolor{bestrow}[\tabcolsep][0pt]}c@{}}
\toprule
 \multicolumn{1}{c}{\textbf{Method}}
 & \multicolumn{1}{c}{\textbf{Generalization}}
 & \multicolumn{1}{c}{\textbf{Precision}}
 & \multicolumn{1}{c}{\textbf{Long-horizon}}
 & \multicolumn{1}{c}{\textbf{Memory}}
 & \multicolumn{1}{c}{\textbf{Open}}
 & \multicolumn{1}
   {>{\columncolor{bestrow}[\tabcolsep][0pt]}c}
   {\textbf{Average}} \\
\midrule
\multicolumn{6}{@{}l}
{\cellcolor{white}\textcolor{hdrgray}{\textbf{VLA/WAM}}}
& \cellcolor{bestrow} \\
Awomo-0.5~\cite{team2026awomo}
& 23.84 & 33.50 & 26.75 & 41.22 & 22.92 & 29.65 \\
Simate-beta
& 27.95 & 26.92 & 43.42 & 33.00 & 8.50 & 27.96 \\
Rex-M1 Preview
& 26.05 & 23.83 & 33.00 & 48.22 & 6.08 & 27.44 \\
$\pi_{0.5}$~\cite{intelligence2025pi_}
& 8.17 & 5.50 & 14.67 & 4.67 & 1.67 & 6.93 \\
VPP2~\cite{guo2026video}
& 29.50 & 35.17 & 37.00 & 55.56 & 4.08 & 32.26 \\
WALL-OSS-1.0-lite~\cite{zhai2025igniting}
& 37.94 & 29.08 & 32.25 & 56.00 & 19.58 & 34.97 \\
\midrule
\multicolumn{6}{@{}l}
{\cellcolor{white}\textcolor{hdrbrown}{\textbf{Agent}}}
& \cellcolor{bestrow} \\
PhysicalRSI
& 15.62 & 32.50 & 37.33 & 46.56 & 24.92 & 31.38 \\
EmbodiedEvo~\cite{li2026embodiedevo}
& 30.83 & 16.25 & 21.75 & 76.67 & 49.25 & 38.95 \\
PyRUA-Lean~\cite{si2026fewer}
& 43.17 & 38.25 & 43.75 & 68.33
& \textbf{58.25} & 50.35 \\
\midrule
Ours
& \textbf{64.67}
& \textbf{43.90}
& \textbf{44.25}
& \textbf{82.00}
& 54.30
& \textbf{57.82} \\
\bottomrule
\end{tabular*}}
\end{table*}

\paragraph{Benchmarks.}
The evaluation covers the RoboDojo capability suite, 50 dual-arm tasks from RoboTwin 2.0, and the 50 tasks in RoboCasa365's Target50 set~\cite{chen2026robodojo,chen2025robotwin,nasiriany2026robocasa365}. We sample 5 seeds for each task. RoboDojo assesses Generalization, Precision, Long-horizon, Memory and Open tasks. We report category-level success rates for RoboTwin 2.0 and RoboCasa365, together with task scores and success rates for RoboDojo.

\paragraph{Agents and shared components.}
In the RPent~\cite{zhang2026harnessvla} comparison on RoboTwin 2.0 and RoboCasa365, both agents use GPT-6 Astra at high reasoning effort through the Codex CLI~\cite{openai2026gpt6astra}. They share the robot stacks, primitive implementations and frozen VLA policies. SAM-3~\cite{carion2026sam} and RLDX-1~\cite{kim2026rldx} are used in RoboCasa365. The RPent baseline invokes primitives through tool calls, whereas our framework composes them through a Python interface. Both receive the same operating guides where available. This comparison evaluates the complete systems, including action composition and experience-derived knowledge. RoboDojo reference methods retain their reported evaluation protocols.

\paragraph{Evaluation.}
The results for our framework are obtained through two stages of experience acquisition and evaluation. During acquisition, we sample four seeds for iterative exploration and improvement with corresponding task demonstration. Successful and unsuccessful attempts are reviewed to extract reusable knowledge and strategies, which are consolidated into memory and the strategy library. This accumulated guidance informs subsequent exploration, allowing the agent to refine its action selection and recovery strategies. During evaluation, we freeze the resulting knowledge snapshot and execute each task using five sampled seeds. Each evaluation episode begins with fresh working context and retrieves the consolidated guidance, with persistent knowledge updates disabled. The underlying VLM parameters remain fixed throughout both stages. For Fig.~6 and Table~1, success rates are computed by averaging binary completion outcomes over the five seeds and then across tasks within each category, following Eq.~(8) with $S=5$. Figure~4 applies the same averaging procedure to RoboDojo's graded task scores. The overall average in Table~1 is the unweighted mean of the success rates across the five capability dimensions.

\subsection{Evaluation Metrics}
\label{sec:exp_metrics}

Binary task completion is determined by each benchmark's evaluator. For task $t$ and seed $s$, let $y_{t,s}\in\{0,1\}$ denote official success. For a benchmark with $T$ tasks and $S$ seeds per task, task-macro success rate in percent and its difference from the baseline are
\begin{align}
\mathrm{SR}
&=\frac{1}{TS}
\sum_{t=1}^{T}\sum_{s=1}^{S}y_{t,s},
\label{eq:exp_sr}
\end{align}
Differences in success rate are reported in percentage. RoboDojo also provides a graded progress score on a $0$--$100$ scale, with differences reported in task-score points. We report task score separately from success rate across the five capability dimensions. The category-balanced average in Table~\ref{tab:experience-conditions} is the unweighted mean of their success rates. Agent-caused invalid actions, planning failures and budget exhaustion remain in the success denominator.

\subsection{Overall Manipulation Performance}
\label{sec:exp_main}

Our framework improves both task progress and task completion on RoboDojo with the underlying VLM fixed. As reported in Table~\ref{tab:experience-conditions}, it achieves the highest category-balanced success rate among the listed methods, reaching $57.82\%$ compared with $50.35\%$ for PyRUA-Lean, a gain of $7.47 \%$. Figure~\ref{fig:robodojo_scores} further shows the highest task score across all five capability dimensions. The improvement in both metrics shows that the performance advantage extends from graded task progress to complete task execution.

\begin{figure}[t]
  \centering
  \includegraphics[width=\columnwidth]{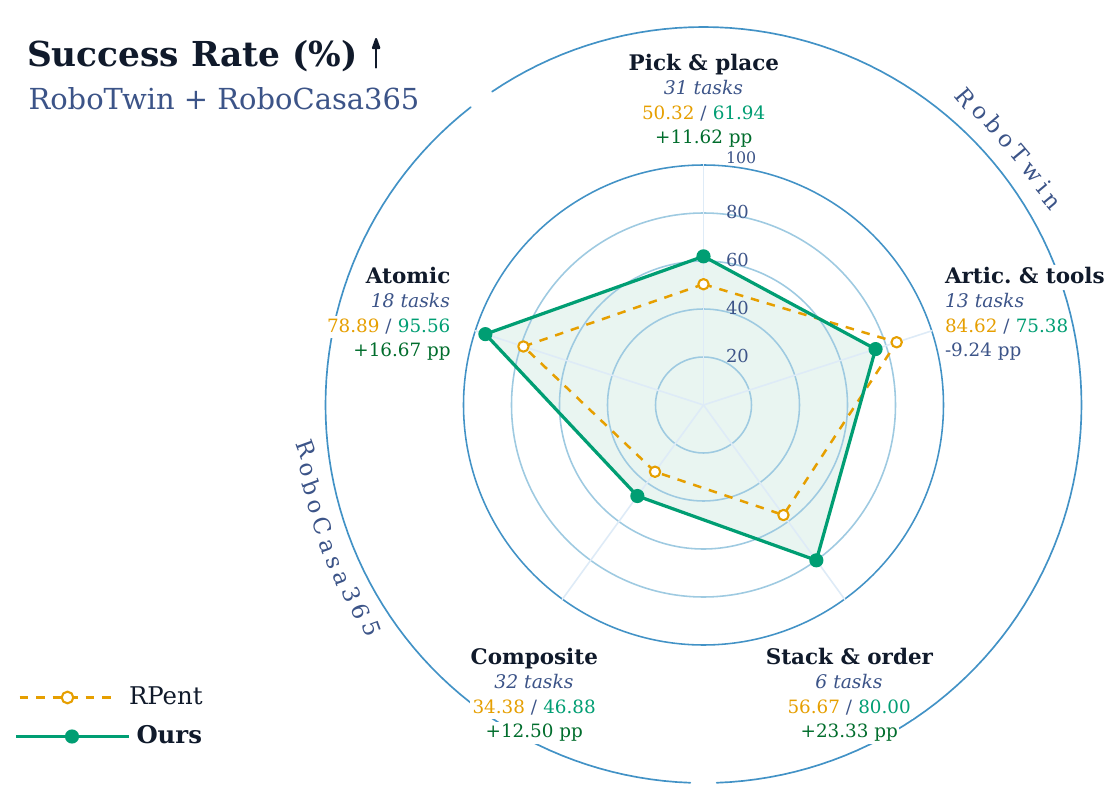}
  \caption{\textbf{Success rates on RoboTwin 2.0 and RoboCasa365.}
  Our framework (solid green) is compared with RPent (dashed amber) using the same VLM, primitive implementations and frozen VLA policies.
  Each axis is one task category, annotated with its task count, RPent/ours success rates (\%) and the gain in success rate.
  Our framework improves four of the five categories, most on Stack \& order ($+23.33$) and Atomic ($+16.67$).}
  \label{fig:radar_robodojo}
\end{figure}

Figure~\ref{fig:radar_robodojo} shows additional gains on RoboTwin 2.0 and RoboCasa365. On RoboTwin 2.0, success rates increase from $50.32\%$ to $61.94\%$ for Pick \& place and from $56.67\%$ to $80.0\%$ for Stack \& order, gains of $11.62 \%$ and $23.33 \%$ over RPent. On RoboCasa365, success rates increase from $78.89\%$ to $95.56\%$ for Atomic tasks and from $34.38\%$ to $46.88\%$ for Composite tasks, gains of $16.67 \%$ and $12.5 \%$. These results extend the observed benefits to both individual manipulation operations and tasks involving ordering and composition.

\subsection{Capability Analysis on RoboDojo}
\label{sec:exp_capability}

\paragraph{Task progress across capability dimensions.}
Figure~\ref{fig:robodojo_scores} shows higher task scores for our framework in all five capability dimensions. The largest improvement over PyRUA-Lean occurs in Generalization, where the score increases from $43.17$ to $68.87$, a gain of $25.70$ points. Long-horizon score increases from $43.75$ to $59.70$, a gain of $15.95$ points, and Memory score rises from $68.33$ to $82.10$, a gain of $13.77$ points. Precision and Open scores reach $49.88$ and $59.49$, improving by $11.63$ and $1.24$ points, respectively. The gains in Generalization, Long-horizon and Memory are consistent with the framework's emphasis on retaining conditional strategies and consulting them throughout task execution.

\paragraph{Task completion and performance.}
Table~\ref{tab:experience-conditions} reports the complementary success-rate comparison. Our framework achieves the highest success rate in four of the five capability dimensions. The strongest improvements over PyRUA-Lean are in Generalization and Memory, which reach $64.67\%$ and $82.00\%$, exceeding the baseline by $21.50$ and $13.67$. Precision success increases from $38.25\%$ to $43.9\%$, while Long-horizon success increases from $43.75\%$ to $44.25\%$. The score and success-rate results characterize different aspects of execution. In Long-horizon tasks, the $15.95$ task score improvement indicates greater task progress, while the $0.50 \% $ success improvement describes the change in complete task execution. Generalization and Memory exhibit gains in both measures, providing the clearest capability-level evidence for the framework's emphasis on reusable guidance. This pattern is consistent with the intended roles of applicability conditions, persistent knowledge and outcome checks.

\subsection{Learning from robot interaction and video}
\label{sec:exp_learning}

Figure~\ref{fig:in_context_robodojo} examines performance over five sequential passes through the same 54 RoboDojo tasks. Each pass uses one seed per task, with successive passes using a new seed. The first pass is executed before review. After each pass, the accumulated experience is reviewed, and the resulting memory and knowledge are retained for subsequent execution. The fifth pass therefore incorporates experience from four preceding passes. Each plotted point summarizes the episodes in its corresponding pass. Let $q_{t,k}\in[0,100]$ denote the task score obtained on task $t$ in pass $k$ under the knowledge available during that execution. The reported score is
\begin{equation}
\mathrm{Score}_{k}
=
\frac{1}{N}\sum_{t=1}^{N}q_{t,k},
\qquad
k\in\{1,\ldots,5\},
\label{eq:exp_sequential_score}
\end{equation}
\noindent where $N$ is total number of episodes.

This sequential evaluation measures performance during experience accumulation across tasks. Both conditions begin at a task score of approximately $31.60$. The interaction-only condition reaches $55.25$ in the fifth pass, an increase of $23.65$ task-score points from the first pass, while the VLM parameters remain fixed. The video-assisted condition reaches $65.40$ in the same pass, yielding an additional gain of approximately $10.15$ task-score points. Video guidance provides an advantage from the second pass onward. In the second pass, the video-assisted condition reaches approximately $57.41$, exceeding the approximately $55.25$ attained by the interaction-only condition in the fifth pass. This comparison shows that demonstration-derived guidance improves performance earlier in the learning sequence and complements experience acquired through the agent's own interactions. The learning curves are consistent with the complementary roles of the two experience sources. Interaction histories provide evidence about attempted actions and their observed outcomes, while video review supplies additional subgoals and constraints for subsequent decisions. Together, these results support experience-driven adaptation with a fixed VLM.

\section{Limitations}
Our evaluation focuses on simulated manipulation with predefined perception and control interfaces. Extending the framework to physical robots would enable evaluation under real-world sensing errors and uncertain contact. In addition, video-derived knowledge depends on the interpretation of sampled observations, which may leave contact forces and occluded interactions unresolved. Richer sensory feedback and targeted execution tests could help establish when this guidance applies. Finally, longer evaluations with disjoint acquisition and target task identities would clarify transfer, while extended task sequences would test retention and knowledge consistency as the strategy library grows.

\section{Conclusion}
Our results show that robotic task performance can improve through experience accumulation while the underlying vision--language model remains fixed. Improvements in both task score and success rate on Generalization and Memory tasks support the value of reusable conditional guidance. On RoboDojo, our framework achieves the highest category-balanced success rate among the compared methods at $57.82\%$, exceeding PyRUA-Lean by $7.47 \%$ . Video demonstrations further improve task score by $10.15$ points over interaction-only learning in the fifth pass, suggesting that observed subgoals and constraints complement lessons obtained through interaction. These findings support developing agents that expand their task-solving capabilities by consolidating demonstrations and interaction experience into knowledge for subsequent decisions.

\end{document}